%% file: main.tex
\documentclass[10pt,twocolumn,letterpaper]{article}

\usepackage[pagenumbers]{cvpr}
\input{preamble}
\usepackage{microtype}

\definecolor{cvprblue}{rgb}{0.21,0.49,0.74}
\usepackage[breaklinks,colorlinks,allcolors=cvprblue]{hyperref}

\title{RoboIntervene: A Dataset for Learning When to Step In\\and How to Recover Robot Policy Execution}
\input{authors}

\begin{document}
\raggedbottom
\clubpenalty=10000
\widowpenalty=10000
\maketitle

\input{sec/abstract}
\input{sec/teaser}
\input{sec/introduction}
\input{sec/related_work}

\input{sec/method}
\input{sec/benchmark}
\input{sec/experiments}
\begin{samepage}
\input{sec/conclusion}
\par
\end{samepage}

\input{sec/llm_statement}

{
    \fontsize{8.8}{10.1}\selectfont
    \setlength{\bibsep}{0.5pt plus 0.5pt}
    \bibliographystyle{ieeenat_fullname}
    \bibliography{main}
}

\end{document}

%% file: preamble.tex
\usepackage{booktabs}
\usepackage{amsmath,amssymb}
\usepackage{tikz}
\usetikzlibrary{arrows.meta,shapes.geometric,fit,calc,positioning}
\definecolor{ivblue}{HTML}{0072B2}
\definecolor{ivorange}{HTML}{E69F00}
\definecolor{ivgreen}{HTML}{009E73}
\definecolor{outlineblue}{rgb}{0.10,0.25,0.60}

\usepackage{xcolor}

\usepackage{placeins}

%% file: authors.tex
\author{%
  Cixiao Zhang\textsuperscript{1}\quad Jingwei Xu\textsuperscript{2}\quad
  Mufan Liu\textsuperscript{1}\quad Runhao Li\textsuperscript{3}\quad
  Yanhao Liu\textsuperscript{1}\\[2pt]
  Xiangyu Xu\textsuperscript{4}\quad Yehan Zhao\textsuperscript{5}\quad
  Zhenbo Yu\textsuperscript{1}\quad Yin Xu\textsuperscript{1}\\[6pt]
  {\normalsize \textsuperscript{1}Shanghai Jiao Tong University\quad
    \textsuperscript{2}NovaCore\quad \textsuperscript{3}Nanyang Technological University}\\
  {\normalsize \textsuperscript{4}University of Michigan\quad
    \textsuperscript{5}Tianjin University}%
}

%% file: sec/abstract.tex
\begin{abstract}
Robot policies such as vision--language--action (VLA) and world-action
models (WAMs) can deviate from task goals without recognizing it.
Effective intervention requires deciding when to step in and how to
recover from the resulting state. Existing failure and recovery datasets
offer limited data from multiple policies pairing intervention points
with successful correction trajectories. We introduce
\textsc{RoboIntervene}, a dataset that pairs task-dependent intervention
annotations from multiple VLA and WAM policies with successful tool-call
correction trajectories. We collect naturally occurring errors in VLA
and WAM rollouts across three simulation platforms and annotate
intervention points combining task-dependent rules with human review.
The correction subset retains high-quality tool-call trajectories that
satisfy local recovery conditions, each linked to its source intervention
point. \textsc{RoboIntervene} contains 12,230 curated successful correction
trajectories. Using this supervision, we train \textsc{RoboIntervene-Base}
for intervention judgment and executable correction generation.
In closed-loop evaluation, our intervention procedure yields relative
improvements of 18.94\%, 13.42\%, and 21.50\% in $\pi_{0.5}$ task success
on LIBERO-PRO, RoboTwin 2.0, and RoboDojo, respectively.
\textsc{RoboIntervene} will be publicly released.
\end{abstract}

%% file: sec/teaser.tex
\begin{figure*}[t]
\centering
\includegraphics[width=0.96\textwidth]{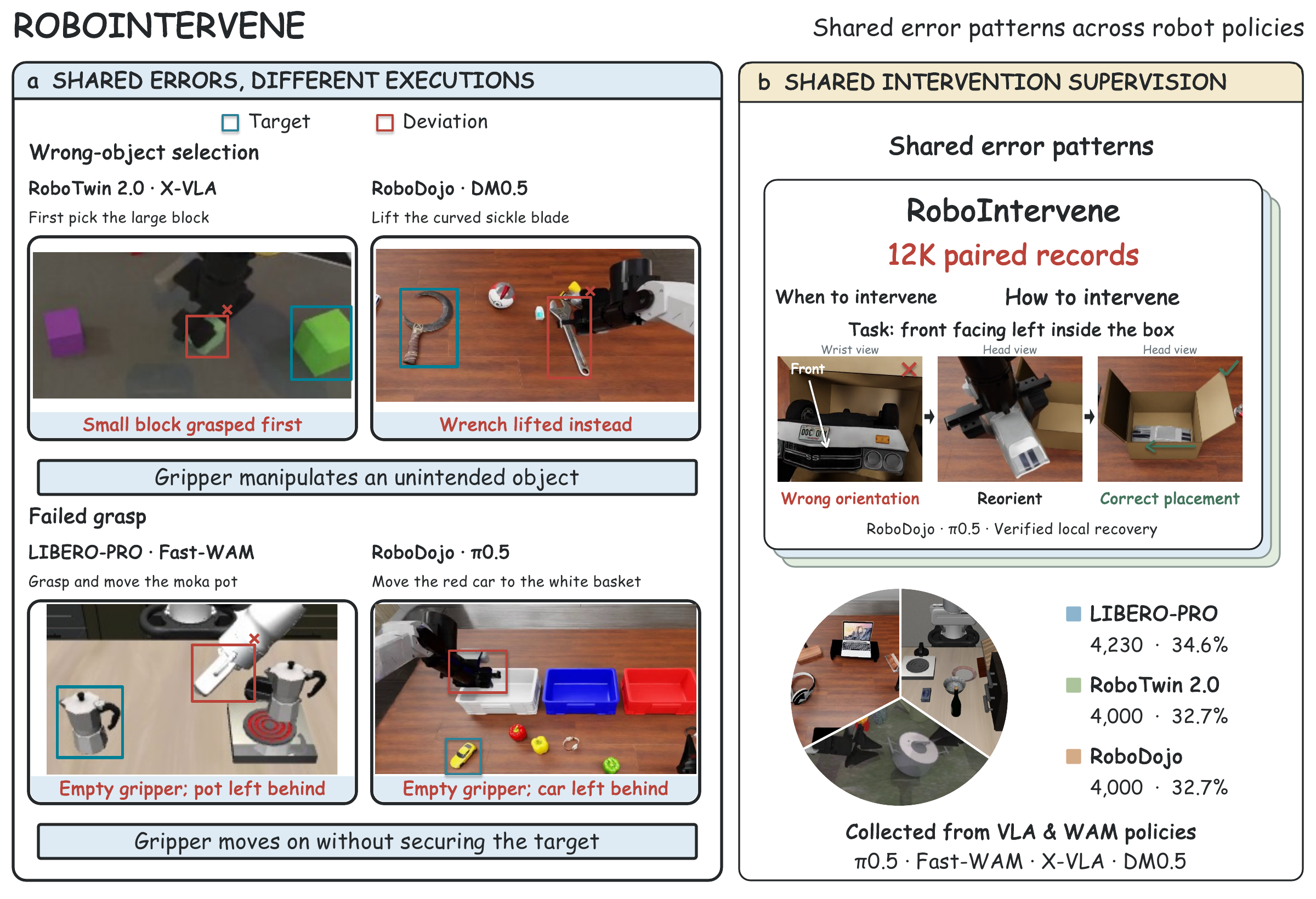}
\caption{\textbf{Shared errors motivate \textsc{RoboIntervene}.}
\textbf{(a)} Wrong-object selection and failed grasps recur across policies.
\textbf{(b)} Intervention--correction pairs teach when and how to intervene;
the example shows car reorientation and verified local recovery.}
\label{fig:teaser}
\end{figure*}

%% file: sec/introduction.tex
\section{Introduction}
\label{sec:introduction}

Vision--language--action (VLA) models and world-action models (WAMs)
execute manipulation tasks from language instructions and visual
observations
\cite{zitkovich2023rt2,kim2025openvla,black2025pi0,black2025pi05,yuan2026fastwam}.
Yet unfamiliar objects or conditions can cause them to stray from
the task goal while continuing to act. External supervision can identify such deviations and help correct
the execution. Learning this intervention behavior requires training data that captures when such deviations warrant
intervention and how to recover from the corresponding states.

Prior work has studied different aspects of robot execution failures,
including scripted failures and failure reasoning~\cite{duan2025aha,ye2025robofac},
runtime failure alerts~\cite{gu2025safe,seligmann2026vlafail},
and annotated fault times and spatial corrections~\cite{yan2026can}.
However, these studies provide limited training data linking intervention
decisions to corrections executed from the affected states.
Drawing on how human supervisors judge the need for intervention from
task goals and execution history, regardless of the policy controlling
the robot, we ask whether shared error patterns can support learning
intervention behavior that transfers across policies.
This motivates a dataset linking intervention decisions to executed
corrections and their outcomes.

Building on this motivation, we identify three challenges in constructing
intervention data. First, semantically similar errors can manifest
differently in visual observations across platforms, tasks, and policies,
making it difficult to annotate them consistently. Second, accurately locating intervention points is difficult:
identifying an error does not establish when intervention becomes
necessary. This requires interpreting the evolving execution in light
of task requirements and prior actions. Third, correction
supervision requires executing proposed repairs from the corresponding intervention states. Generated attempts vary in validity and quality, and their
trajectories are needed to assess whether local recovery was achieved.

To address these challenges, we introduce \textsc{RoboIntervene},
a dataset for learning transferable intervention behavior that
connects when to step in with how to recover robot policy execution
(Fig.~\ref{fig:teaser}). We generate new policy rollouts within established
simulation environments and construct intervention supervision through
task-aware annotation and executed corrections. We collect successful and failed rollouts
on RoboDojo~\cite{chen2026robodojo},
RoboTwin 2.0~\cite{chen2025robotwin}, and
LIBERO-PRO~\cite{zhou2025liberopro}, using policies including
$\pi_{0.5}$~\cite{black2025pi05},
Fast-WAM~\cite{yuan2026fastwam},
DM0.5~\cite{dexmal2026dm05}, and
X-VLA~\cite{zheng2026xvla}.
Our annotation framework pairs shared error categories with task-specific
intervention rules. Frontier models and human reviewers refine these rules
through feedback on annotation results (Sec.~\ref{sec:annotation}). We apply
the rules to execution videos and simulator-state information to locate
intervention points, taking task requirements and prior execution into
account. We consolidate continuing errors into events and construct clips
labeled for intervention or continued execution. We then restore retained
intervention states, execute agent-generated tool-call programs,
and assess recovery against explicit acceptance conditions.
We retain high-quality successful correction trajectories, each
linked to its source intervention point, while intervention clips
without a retained correction remain available for detection training.

To evaluate the supervision provided by \textsc{RoboIntervene}, we
fine-tune Qwen3.8-27B on intervention and correction data to learn when
and how to intervene. The resulting Monitor and Corrector together form
\textsc{RoboIntervene-Base}. On held-out intervention judgments across
three platforms, the Monitor achieves a pooled F1 of 89.93\%, improving
on the original Qwen checkpoint on each platform. In closed-loop
evaluation, our intervention procedure raises $\pi_{0.5}$ task success
from 58.75\% to 69.88\% on LIBERO-PRO and from 48.45\% to 54.95\%
on RoboTwin 2.0, relative gains of 18.94\% and 13.42\%, respectively.
These results show that the dataset supports both recognizing the need
for intervention and improving task completion through executed corrections.

Our main contributions are:
\begin{itemize}
  \item We introduce \textsc{RoboIntervene}, a dataset for learning
        when and how to intervene in robot policy execution, with
        task-dependent intervention annotations and 12,230 successful
        correction trajectories linked to their source intervention points.

  \item We establish \textsc{RoboIntervene-Base}, a baseline trained
        on this supervision to judge when intervention is needed
        and generate executable tool-call corrections.

  \item We show that the learned intervention behavior improves
        intervention judgment and closed-loop task success across
        three platforms, and transfers to an unseen policy without
        target-policy fine-tuning.
\end{itemize}

%% file: sec/related_work.tex
\section{Related Work}
\label{sec:related-work}

\noindent\textbf{Robot data and intervention supervision.}
Large-scale datasets~\cite{oneill2024open,walke2023bridgedata,khazatsky2024droid}
support visuomotor policy learning~\cite{brohan2023rt1,chi2023diffusionpolicy,ghosh2024octo},
while RoboMIND~\cite{wu2025robomind} also includes failures with annotated causes.
LIBERO~\cite{liu2023libero} and RoboCasa~\cite{nasiriany2024robocasa}
provide simulation tasks and demonstrations; MimicGen~\cite{mandlekar2023mimicgen}
scales demonstrations by adapting them to new scenes.
Corrective data addresses the states that demonstrations miss:
DAgger~\cite{ross2011dagger} queries expert actions on policy-visited states,
DART~\cite{laskey2017dart} induces recovery behavior through noisy demonstrations,
and HG-DAgger~\cite{kelly2019hgdagger} and
ThriftyDAgger~\cite{hoque2022thriftydagger} govern human takeovers.
Sirius~\cite{liu2023sirius}, Compliant Residual DAgger~\cite{xu2025compliant},
Set-Supervised Diffusion Policy~\cite{li2026setsupervised}, and
DITTO-Human~\cite{he2026dittox} use intervention data to improve the executing
policy. \textsc{RoboIntervene} instead supervises intervention judgment
and executable tool-call corrections.

\medskip
\noindent\textbf{Failure understanding and intervention timing.}
KnowNo~\cite{ren2023knowno} uses planner uncertainty to request human help.
For execution failures, AHA~\cite{duan2025aha} perturbs demonstrations to
train failure recognition and explanation, while
RoboFAC~\cite{ye2025robofac} provides video question--answer supervision for
failure diagnosis and corrective reasoning.
SAFE~\cite{gu2025safe} learns failure scores from policy features and
trajectory outcomes; VLA-FAIL~\cite{seligmann2026vlafail} detects feature
deviation and action inconsistency without failure training data.
VLA-FixBench~\cite{yan2026can} evaluates stop and rollback timing and
three-dimensional spatial corrections. Our dataset connects task-dependent
intervention annotations to correction programs and their executed
trajectories, supervising both decisions and recovery from the affected states.

\medskip
\noindent\textbf{Closed-loop intervention and recovery.}
Language-guided robot control grounds plans in skill
feasibility~\cite{ichter2023saycan}, execution
feedback~\cite{huang2023innermonologue}, executable
programs~\cite{liang2023codeaspolicies,singh2023progprompt}, and spatial
constraints~\cite{huang2023voxposer}.
For policy recovery, CycleVLA~\cite{ma2026cyclevla}, FLARE~\cite{zhao2026flare},
and CheckVLA~\cite{liu2026checkvla} use subtask backtracking, learned retry
and reset behaviors, and world-model-guided action repair, respectively.
RESCUE~\cite{ahmedtaristizabal2026rescue} restores simulator and policy states
to compare counterfactual interventions.
Spotter~\cite{li2026spotter} monitors execution, corrects errors, and returns
control, but evaluates zero- and one-shot supervisors rather than learning
intervention behavior from event-level training data.
\textsc{RoboIntervene} supplies data for learning this loop. Retained
corrections satisfy local recovery conditions; closed-loop evaluation
separately measures task success after the original policy resumes.

%% file: sec/method.tex
\begin{table}[!t]
\centering
\caption{Intervention and correction datasets. Policy: policy-generated failures;
Time: intervention/failure timing; Corr.: correction targets;
Code: tool calls; Exec.: paired recovery trajectories.
Scale reports QA pairs, trajectories, or correction pairs.}
\label{tab:dataset-comparison}
\footnotesize
\setlength{\tabcolsep}{1.5pt}
\renewcommand{\arraystretch}{1.12}
\begin{tabular*}{\columnwidth}{@{\extracolsep{\fill}}lcccccc@{}}
\toprule
Dataset & Policy & Time & Corr. & Code & Exec. & Scale \\
\midrule
RoboMIND~\cite{wu2025robomind} & $\times$ & $\times$ & $\times$ & $\times$ & $\times$ & 5.0K traj. \\
AHA~\cite{duan2025aha} & $\times$ & $\times$ & $\times$ & $\times$ & $\times$ & 49K QA pairs \\
RoboFAC~\cite{ye2025robofac} & $\times$ & $\times$ & $\checkmark$ & $\times$ & $\times$ & 9.4K traj. \\
ViFailback~\cite{zeng2026vifailback} & $\checkmark$ & $\checkmark$ & $\checkmark$ & $\times$ & $\times$ & 5.2K traj. \\
VLA-FixBench~\cite{yan2026can} & $\checkmark$ & $\checkmark$ & $\checkmark$ & $\times$ & $\times$ & 6.0K traj. \\
REBOOT~\cite{oforiampofo2026reboot} & $\times$ & $\times$ & $\checkmark$ & $\times$ & $\checkmark$ & 2.2K traj. \\
\midrule
SutureBot~\cite{haworth2025suturebot} & $\checkmark$ & $\times$ & $\checkmark$ & $\times$ & $\checkmark$ & 1.9K traj. \\
\midrule
\textbf{RoboIntervene} & $\checkmark$ & $\checkmark$ & $\checkmark$ & $\checkmark$ & $\checkmark$ & \textbf{12.2K pairs} \\
\bottomrule
\end{tabular*}
\end{table}

\section{\textsc{RoboIntervene}: Dataset Construction}
\label{sec:method}
\label{sec:events}
\label{sec:collection}
\label{sec:annotation}
\label{sec:taxonomy}
\label{sec:correction}

\noindent\textbf{Dataset Overview.}
\textsc{RoboIntervene} provides three linked components for learning when
to intervene and how to recover robot policy execution
(Fig.~\ref{fig:construction}). \emph{Full policy rollouts} retain successful
and failed executions, with intervention points annotated throughout failed
rollouts. \emph{Intervention-decision clips} distinguish execution requiring
intervention from execution that can continue. \emph{Correction records}
contain high-quality successful trajectories and their executed code. Each
record links back to its source intervention point. Intervention clips
remain in the dataset even when no correction trajectory passes curation.

Each positive intervention clip isolates one error event and its local recovery
goal, matching the intended cycle of monitoring, takeover, correction,
handover, and renewed monitoring.
Table~\ref{tab:dataset-comparison} compares the execution sources and
supervision provided by related resources, distinguishing correction
guidance from recovery executed at the corresponding failure states.
AHA counts training QA pairs; RoboFAC and RoboMIND count failure
trajectories. SutureBot contains 1,890 demonstrations, including 454
recoveries from policy-identified failure states. \textsc{RoboIntervene} connects annotated intervention points in
VLA and WAM rollouts to executable correction programs, their trajectories,
and verified local recovery, providing supervision for both
intervention judgment and corrective execution.

\input{sec/construction_figure}

We use the task definitions and simulation
infrastructure of LIBERO-PRO~\cite{zhou2025liberopro},
RoboTwin 2.0~\cite{chen2025robotwin}, and RoboDojo~\cite{chen2026robodojo}
to construct collection scenes under each platform's task constraints.
For selected tasks, we also vary the state at which the policy starts,
from cans already grasped on RoboTwin 2.0 to mugs already on the rack
on RoboDojo. In selected RoboDojo tasks, we also recombine familiar asset models
into sets absent from the corresponding public test layouts.
We generate new policy rollouts in these scenes, annotate and curate
intervention clips, and execute correction programs from restored
intervention states to collect successful recovery trajectories.
Collection episodes are kept separate from the benchmark test episodes
used for evaluation. We collect $\pi_{0.5}$ rollouts across all three
platforms, with additional Fast-WAM rollouts on LIBERO-PRO, X-VLA rollouts
on RoboTwin 2.0, and DM0.5 rollouts on RoboDojo. We use official checkpoints
released for the corresponding platforms. Collecting from multiple policies allows
us to study recurring error patterns across policies and execution settings.
We clean intervention clips and retain corrections only after successful
local recovery and quality filtering. The collection comprises 29,000 policy rollouts, 14,116 positive
intervention clips, and 12,230 high-quality successful correction
trajectories. Each retained trajectory is paired with a unique annotated
intervention point. The correction collection includes 4,230 trajectories
from LIBERO-PRO and 4,000 each from RoboTwin 2.0 and RoboDojo
(Fig.~\ref{fig:teaser}b).

\noindent\textbf{Policy Rollout Collection.}
We record full execution videos and retain both successful and failed
rollouts under each platform's native evaluation criteria. These recordings
provide the original policy behavior for intervention annotation.

We also save simulator-state snapshots and executed actions. Together,
these records allow us to restore annotated intervention states and collect
corrections from the corresponding points in execution. We check
restoration before executing corrections; platform-specific recording and
restoration settings are described in Sec.~\ref{sec:recording-settings}.

\noindent\textbf{Intervention Annotation and Decision Clips.}
We organize eight shared error categories into three groups
(Fig.~\ref{fig:construction}a). The \emph{task requirements} group covers
object selection and sorting errors and sequencing and constraint
violations. The \emph{object control} group covers grasping and control
failures and instability or material loss after control has been
established. The \emph{execution and progress} group includes four
categories: alignment and placement errors; collisions, obstructions, and
damage to achieved goals; lack of progress and ineffective repetition; and
skill-specific execution failures. Each event receives a primary category
and may have auxiliary labels.

Frontier language models use these definitions, task descriptions, and
available simulator-state information to propose task-specific intervention
rules. The annotation model applies the rules to execution videos and
simulator state, assigning error categories and marking when current and
past evidence warrants intervention, accounting for permitted retries and
valid task behavior. Human--model review identifies missed events, false
detections, and timing disagreements. Feedback updates both shared
principles and task-specific rules, which are reapplied before final human
review. We merge each intervention point with the consequences of the same
continuous error into one event before extracting clips. The first clip
typically spans the video beginning to the first intervention point;
subsequent clips span confirmed recovery from all preceding problems to
the next intervention point. We retain clips only when prior errors are
confirmed resolved and the history needed for judgment is preserved. Clips requiring
no intervention are constructed under the same task-dependent criteria.

\noindent\textbf{Correction Data Collection and Curation.}
To collect a correction attempt, we restore its intervention state using
the recorded snapshots and actions. A
\emph{local correction task card} specifies the intervention reason, target
object, local recovery goal, handover condition, and detailed acceptance
conditions. The goal defines what to restore, while the handover condition
states when to return control. Acceptance conditions guide the selection
and evaluation of correction procedures. The card also includes the
original task, visual context, and conditions to preserve, such as completed
subgoals, support relationships, and task-specific arm requirements. Current
and relevant pre-intervention views identify the referenced objects.

GPT-6.1 Sol with high reasoning effort follows the task card to generate
and execute correction code through the HexaShell
harness~\cite{gao2026hexashellharnessexploringlimits}. We save the code, completed tool calls,
observations, and trajectories as a separate branch linked to the source
rollout and intervention state.

We identify successful corrections using simulator-side information and
human review against the task card's acceptance conditions. We then
inspect their execution details and filter low-quality trajectories,
retaining a curated set of high-quality successful corrections.

%% file: sec/construction_figure.tex
\begin{figure*}[t]
\centering
\includegraphics[width=\textwidth]{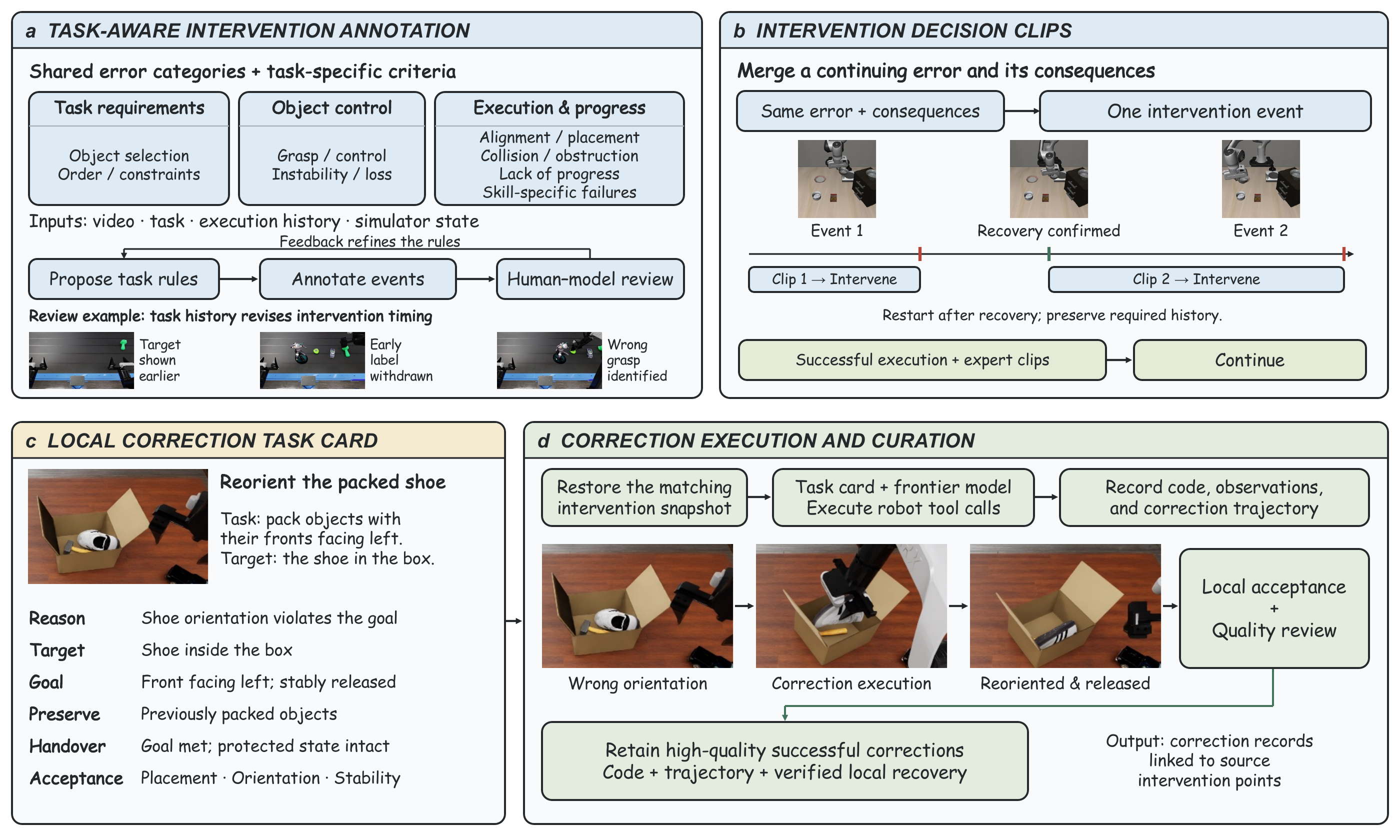}
\caption{\textbf{Constructing \textsc{RoboIntervene}.}
\textbf{(a)} Rule-guided annotation with human--model review.
\textbf{(b)} Event consolidation and intervention/continue clip construction.
\textbf{(c)} Local correction task cards.
\textbf{(d)} Correction execution, acceptance checks, and quality filtering.
Panels (c--d) follow the same correction record.}
\label{fig:construction}
\end{figure*}

%% file: sec/benchmark.tex
\section{\textsc{RoboIntervene-Base}: Model Training}
\label{sec:model}
\label{sec:base}
\label{sec:training}

\noindent\textbf{Loss functions.}
We train intervention judgment and correction generation with two supervised
objectives. For intervention judgment, $\mathcal{D}_{+}$ contains curated
clips ending at an intervention point, while $\mathcal{D}_{-}$ contains
clips from successful policy executions and expert demonstrations.
Their decision targets are \texttt{intervene} and \texttt{continue}, respectively.
Given the task instruction, reference views, and available execution history
$x_i$, the model predicts this decision and its associated annotations.
Let $\ell_i^{\mathrm{dec}}$ and $\ell_i^{\mathrm{aux}}$ denote the mean
negative log-likelihoods of the decision tokens and remaining annotated
response tokens, respectively. We minimize
\begin{equation}
\mathcal{L}_D = \frac{1}{N_D}
\sum_{s\in\{+,-\}}\sum_{i\in\mathcal{D}_s}
\left(\ell_i^{\mathrm{dec}}+\lambda\ell_i^{\mathrm{aux}}\right),
\label{eq:intervention-sft}
\end{equation}
where $N_D=|\mathcal{D}_{+}|+|\mathcal{D}_{-}|$.
Auxiliary annotations include the error category, reason, correction goal,
and handover condition where applicable. Separate token normalization
keeps explanation length from changing the decision's relative weight.

For correction generation, we extract assistant replies from high-quality
successful correction trajectories. Each input $x_i^C$ includes the task,
local goal, handover condition, remaining budget, and observation and tool
history; the target $y_i^C$ contains the recorded assistant reply, including
tool calls and any accompanying reasoning.
A mask $m_i\in\{0,1\}$ excludes low-quality replies, including ineffective
repetition, while preserving their actions and feedback in later context:
\begin{equation}
\mathcal{L}_C = -\frac{1}{\sum_i m_i}
\sum_i\frac{m_i}{L_i}\sum_{j=1}^{L_i}
\log p_{\theta_C}(y^C_{i,j}\mid x_i^C,y^C_{i,<j}),
\label{eq:correction-sft}
\end{equation}
where $L_i$ is the target length. Both losses supervise assistant target
tokens only; inputs and tool returns are masked.

\noindent\textbf{Model implementation.}
We separately fine-tune Qwen3.8-27B with $\mathcal{L}_D$ and
$\mathcal{L}_C$ to obtain the \textit{Monitor} and \textit{Corrector},
collectively named \textsc{RoboIntervene-Base}. We set $\lambda=0.25$
in Eq.~\ref{eq:intervention-sft}. We freeze the vision encoder
and update the language model and visual connector. During execution,
the Monitor requests intervention and specifies its goal and handover
condition. The Corrector executes tool calls, then returns control to the
source policy and monitoring resumes.

%% file: sec/experiments.tex
\providecommand{\expblank}{\textcolor{red}{\textemdash}}
\providecommand{\expna}{\textnormal{N/A}}
\section{Experiments}
\label{sec:experiments}
\label{sec:splits}
\label{sec:metrics}
\label{sec:recording-settings}
\label{sec:collection-settings}
\label{sec:exp-detect}
\label{sec:exp-correct}
\label{sec:exp-closed}
\label{sec:exp-failure}
\label{sec:exp-transfer}
\label{sec:exp-ablation}
\label{sec:exp-audit}

\begin{figure}[!t]
\centering
\includegraphics[width=\columnwidth]{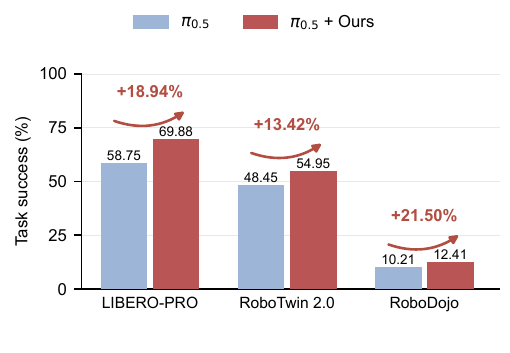}
\caption{Overall closed-loop task success across three platforms.
Curved arrows indicate improvement; labels show relative gains over the policy-only baseline.}
\label{fig:main-results}
\end{figure}

\begin{figure}[!t]
\centering
\includegraphics[width=\columnwidth]{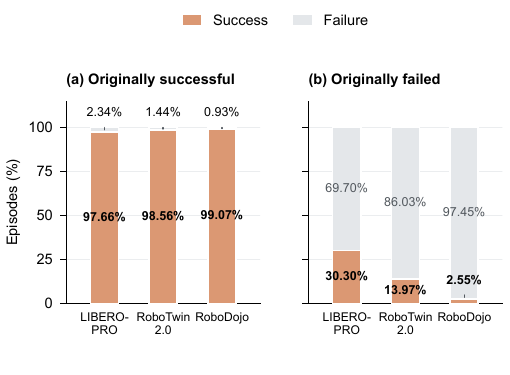}
\caption{Outcomes conditioned on the original policy's result:
\textbf{(a)} originally successful episodes and \textbf{(b)} originally
failed episodes. Each bar is normalized within its platform and outcome group.}
\label{fig:conditional-outcomes}
\end{figure}

\begin{figure}[!t]
\centering
\includegraphics[width=\columnwidth]{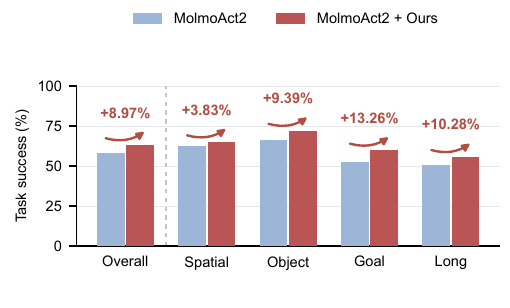}
\caption{Unseen-policy transfer on LIBERO-PRO: MolmoAct2 alone and
with our intervention procedure, overall and by task suite.
Curved arrows indicate improvement; labels show relative gains over the policy-only baseline.}
\label{fig:policy-transfer}
\end{figure}

\begin{table*}[!t]
\centering
\caption{Held-out intervention judgment (\%). Pooled scores aggregate samples across platforms.}
\label{tab:intervention-results}
\small
\setlength{\tabcolsep}{8pt}
\begin{tabular}{@{}llrrr@{}}
\toprule
Platform & Model & P$\uparrow$ & R$\uparrow$ & F1$\uparrow$ \\
\midrule
LIBERO-PRO & Qwen (base) & 47.91 & 14.15 & 21.84 \\
 & Ours (Monitor) & 92.74 & 92.12 & 92.43 \\
\addlinespace[3pt]
RoboTwin 2.0 & Qwen (base) & 22.48 & 54.91 & 31.90 \\
 & Ours (Monitor) & 89.37 & 93.63 & 91.45 \\
\addlinespace[3pt]
RoboDojo & Qwen (base) & 26.24 & 11.86 & 16.33 \\
 & Ours (Monitor) & 74.72 & 90.60 & 81.90 \\
\midrule
Pooled & Ours (Monitor) & 87.88 & 92.07 & 89.93 \\
\bottomrule
\end{tabular}
\end{table*}

\input{sec/correction_cases_figure}

\begin{figure*}[t]
\centering
\includegraphics[width=0.96\textwidth]{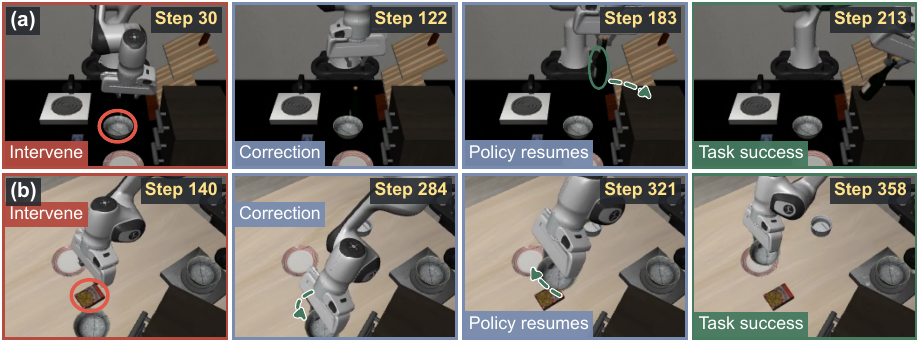}
\caption{\textbf{MolmoAct2 intervention cases on LIBERO-Plus.}
Wrong-object selection: (a) a bowl instead of the wine bottle under
background-texture perturbation; (b) a cheese box instead of the target bowl under
camera-viewpoint perturbation. Archived replays show correction, policy
resumption, and native task success. Green dashed arrows indicate
re-targeting and subsequent object-transfer directions.}
\label{fig:molmo-plus-cases}
\end{figure*}

\begin{figure*}[!t]
\centering
\includegraphics[width=\textwidth]{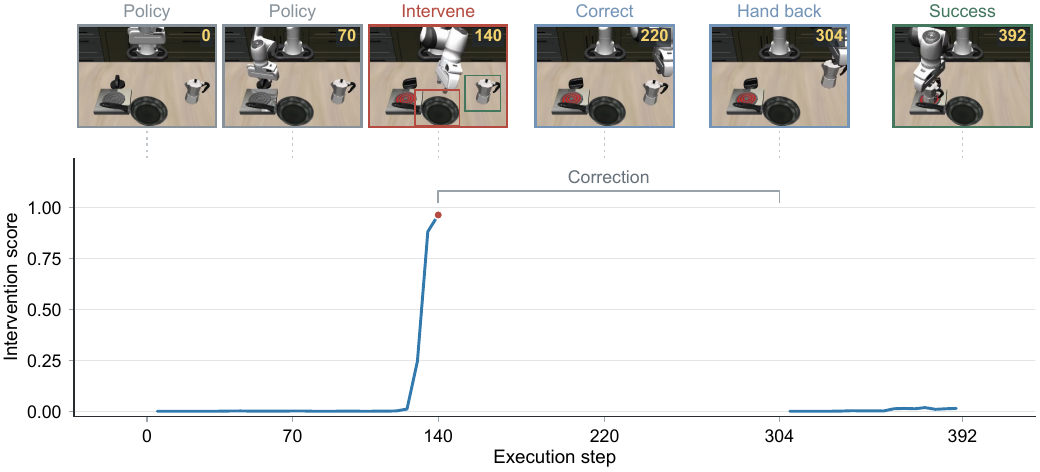}
\caption{\textbf{Intervention scores along a correction episode.}
The policy approaches the pan instead of the target moka pot. Intervention
occurs at step 140, control returns at 304, and the task succeeds at 392.
Scores are recorded online during policy execution; the correction
interval has no Monitor scores.}
\label{fig:intervention-score}
\end{figure*}

We evaluate whether supervision from \textsc{RoboIntervene} improves
closed-loop task success, transfers to an unseen robot policy, and enables
accurate intervention judgment. We then examine recorded correction
sequences to connect these results to execution behavior.

\noindent\textbf{Platforms and base policies.}
We evaluate $\pi_{0.5}$~\cite{black2025pi05} on LIBERO-PRO, RoboTwin 2.0, and RoboDojo. These benchmark test episodes
are separate from those used to construct \textsc{RoboIntervene}.
We use the released
\texttt{pi05\_libero} checkpoint on LIBERO-PRO and the released ARX X5
joint-control checkpoint on RoboDojo~\cite{chen2026robodojo}.
On RoboTwin 2.0, we use the released
\href{https://huggingface.co/motus-robotics/pi0.5_robotwin2}{\texttt{pi0.5\_robotwin2}}
checkpoint from the Motus team.
For unseen-policy evaluation, we use MolmoAct2~\cite{fang2026molmoact2}
with its released LIBERO checkpoint.

\noindent\textbf{Closed-loop task performance.}
We compare $\pi_{0.5}$ alone with the same policy assisted by
\textsc{RoboIntervene-Base} on the three platforms
(Fig.~\ref{fig:main-results}), keeping the robot policy frozen.
During execution, the Monitor estimates the probability that intervention
is needed and triggers intervention according to predefined,
platform-specific threshold rules. Thresholds are selected in advance using
\textsc{RoboIntervene} data separate from both the benchmark test sets and
the held-out judgment test set in Table~\ref{tab:intervention-results}.
They depend only on the platform and remain fixed across robot policies;
LIBERO-Plus uses the LIBERO-PRO threshold. The Corrector acts on the predicted
correction goal and handover conditions, then returns control to the
policy while monitoring continues. This loop uses the Monitor's
predictions rather than annotated correction cards.
\par

Both conditions use matched initial scenes and policy settings. We
report native task success and relative improvements over the policy-only
baseline.

Intervention improves task success across all three platforms
(Fig.~\ref{fig:main-results}). On LIBERO-PRO, success rises from 58.75\%
to 69.88\%, a relative improvement of 18.94\%. On RoboTwin 2.0,
success increases from 48.45\% to 54.95\%, a relative gain of 13.42\%.
RoboDojo success rises from 10.21\% to 12.41\%, a relative gain of
21.50\%.

\begin{samepage}
\noindent\textbf{Recovery and disruption.}
Overall success combines recovery of failed episodes with any disruption
of successful ones. Intervention preserves success in 97.66\%, 98.56\%, and 99.07\% of
originally successful episodes on LIBERO-PRO, RoboTwin 2.0, and RoboDojo,
respectively. It also converts 30.30\%, 13.97\%, and 2.55\% of
originally failed episodes into successes
(Fig.~\ref{fig:conditional-outcomes}).
\par
\end{samepage}

\noindent\textbf{Unseen source policy.}
We evaluate transfer to MolmoAct2~\cite{fang2026molmoact2} on LIBERO-PRO
(Fig.~\ref{fig:policy-transfer}). MolmoAct2-generated rollouts, annotations,
and correction records are excluded from training and model selection.
We use the intervention models trained on the collected policy mixture
without target-policy fine-tuning; all models remain frozen during evaluation.

The comparison uses matched initial states across 160 perturbed task
configurations from the standard LIBERO-PRO test benchmark.
Intervention increases MolmoAct2's success from 58.00\% to 63.20\%
(an 8.97\% relative improvement), with relative gains across all four
suites: 3.83\% on Spatial, 9.39\% on Object, 13.26\% on Goal, and
10.28\% on Long.
The gains across all four suites show that the learned intervention
behavior extends to a policy absent from the training data.

On LIBERO-Plus~\cite{fei2026liberoplus}, the same intervention procedure
increases MolmoAct2 task success from 83.64\% to 86.14\%
(a 2.99\% relative improvement).
Figure~\ref{fig:molmo-plus-cases} illustrates two cases that reach
native task success after correction and policy resumption.

\noindent\textbf{Intervention judgment.}
We compare the fine-tuned Monitor with the original Qwen3.8-27B
checkpoint using identical prompts.
Table~\ref{tab:intervention-results} compares intervention decisions on
a held-out test split of \textsc{RoboIntervene} that is excluded from model
training. Fine-tuning raises
F1 from 21.84\% to 92.43\% on LIBERO-PRO, from 31.90\% to 91.45\%
on RoboTwin 2.0, and from 16.33\% to 81.90\% on RoboDojo. Precision and
recall improve on every platform. The pooled F1 is 89.93\%.

\noindent\textbf{Qualitative analysis.}
The recorded cases illustrate how intervention changes execution.
They show both recovery followed by policy resumption and task completion
during correction.
Figure~\ref{fig:correction-cases}a contrasts a RoboTwin 2.0 rollout that
times out with an intervention that restores progress: the Corrector
lifts the bell, then the original policy places it on the scale.
In Fig.~\ref{fig:correction-cases}b, corrective tool calls lift and reorient
a juice carton before lowering it into the basket, reaching the native
task-success condition during correction.

\FloatBarrier
Figure~\ref{fig:intervention-score} aligns the Monitor's recorded online
intervention scores with execution frames. Scores rise before intervention and remain low after
control returns to the policy in this example.

\FloatBarrier

%% file: sec/correction_cases_figure.tex
\begin{figure*}[!t]
\centering
\includegraphics[width=0.96\textwidth]{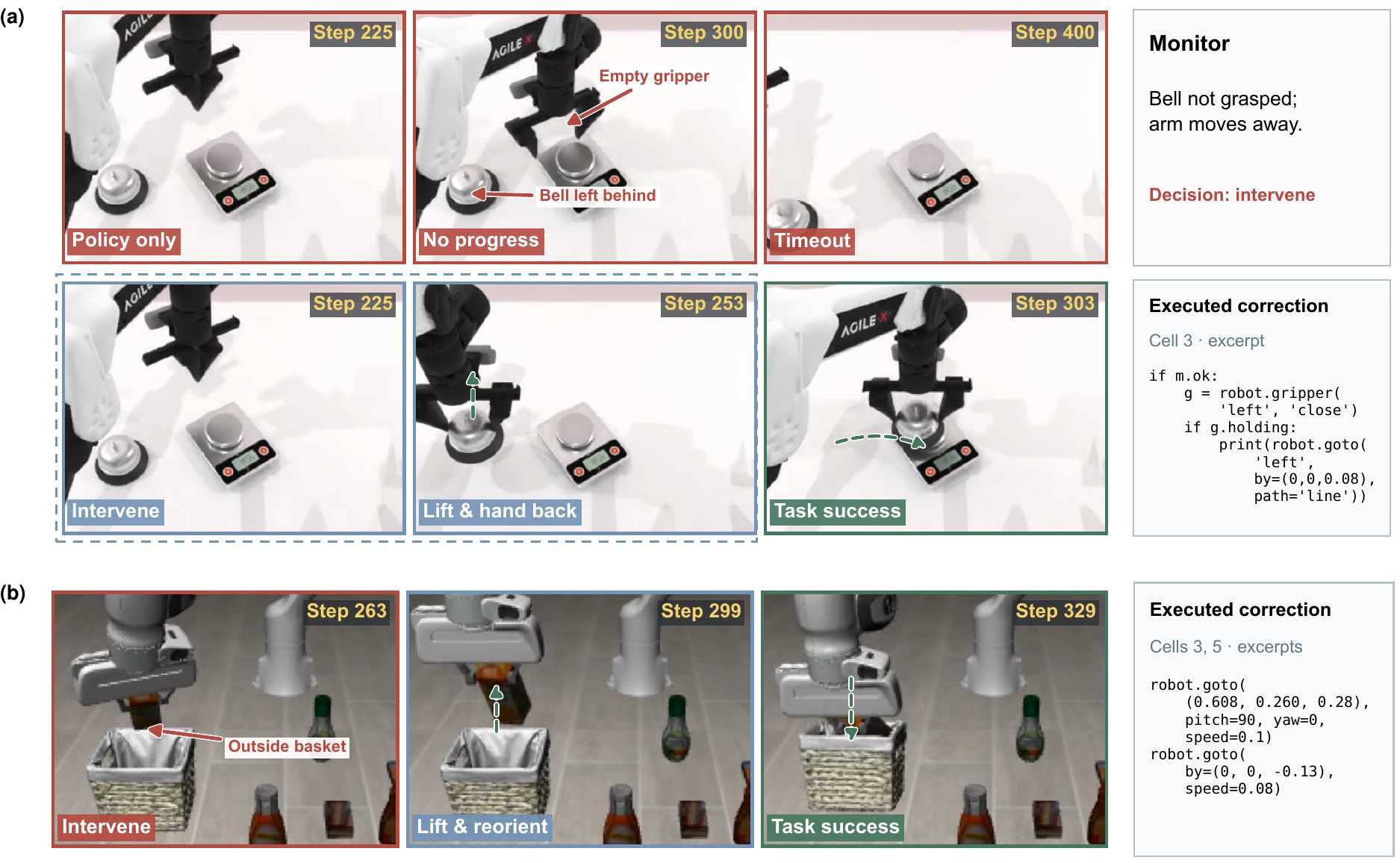}
\caption{\textbf{Correction of different execution errors.}
\textbf{(a) Lack of progress:} original policy (top) versus intervention (bottom).
Control returns at step 253 and the policy succeeds at step 303; frames
are verified simulator replays.
\textbf{(b) Placement/alignment error:} the episode's second intervention reorients and
lowers the juice carton into the basket. Native task success at step 329
terminates execution before release or handover.}
\label{fig:correction-cases}
\end{figure*}

%% file: sec/conclusion.tex
\section{Conclusion}
\label{sec:conclusion}

We introduced \textsc{RoboIntervene}, a dataset linking intervention
decisions in robot policy rollouts to curated executable corrections. It brings together successful and failed executions
from VLA and WAM policies on three simulation platforms, annotated
intervention events, decision clips, and high-quality successful correction trajectories. Shared
error categories and task-specific rules align annotation across tasks,
while state restoration allows corrections to be collected from the
execution states that require help. This supervision trains the
\textsc{RoboIntervene-Base} Monitor to judge when intervention is needed
and its Corrector to generate executable corrections.
Each retained correction is linked to its source intervention point, while
intervention clips need not have a retained correction. By connecting when to
intervene with what happens during corrective execution, the dataset
provides a basis for studying intervention behavior that transfers across
robot policies.

%% file: sec/llm_statement.tex
\section*{LLM Usage Statement}

OpenAI Codex assisted with manuscript preparation, literature and reference
checking, experimental planning, and figure and table implementation.

The authors take responsibility for all submitted content.